\documentclass[conference]{IEEEtran}
\IEEEoverridecommandlockouts
\usepackage{cite}
\usepackage{amsmath,amssymb,amsfonts}
\usepackage{algorithmic}
\usepackage{graphicx}

\usepackage{textcomp}
\usepackage{xcolor}
\usepackage{lipsum,booktabs}

\def\BibTeX{{\rm B\kern-.05em{\sc i\kern-.025em b}\kern-.08em
    T\kern-.1667em\lower.7ex\hbox{E}\kern-.125emX}}
    
\usepackage[acronym,toc]{glossaries}
\usepackage{todonotes} 
\usepackage{graphicx}
\usepackage{soul}
\usepackage{siunitx}
\usepackage{svg}
\usepackage{amsmath}
\usepackage{float}
\usepackage{balance}
\usepackage{comment}

\usepackage{fancyhdr}
\newcolumntype{T}[1]{S[table-format=#1]}
\begin{document}

\title{Highly Stretchable Additively Manufactured Capacitive Proximity and Tactile Sensors for Soft Robotic Systems\\}

\author{

\IEEEauthorblockN{Mohammad Alshawabkeh\IEEEauthorrefmark{1},
Hosam Alagi\IEEEauthorrefmark{2},
Stefan Escaida Navarro\IEEEauthorrefmark{3},\\
Christian Duriez\IEEEauthorrefmark{4},
Bj\"orn Hein\IEEEauthorrefmark{5},
Hubert Zangl \IEEEauthorrefmark{6}
and 
Lisa-Marie Faller\IEEEauthorrefmark{1} }
\thanks{$^{*}$Mohammad Alshawabkeh and Lisa-Marie Faller are with the ADMiRE Research Center (Additive Manufacturing, Intelligent Robotics, Sensors and Engineering), School of Engineering and IT, Carinthia University of Applied Sciences, 9524 Villach, Austria (e-mail: M.Alshawabkeh@fh-kaernten.at). \IEEEauthorrefmark{2}Hosam Alagi is with the Intelligent Process Automation and Robotics Lab (IPR), Karlsruhe Institute of Technology (KIT), 76131 Karlsruhe, Germany. \IEEEauthorrefmark{3}Stefan Escaida Navarro is with O’Higgins University, Rancagua 2820000, Chile. \IEEEauthorrefmark{4} Christian Duriez is with INRIA – Lille – Nord-Europe, 59650 Villeneuve d’Ascq, France. \IEEEauthorrefmark{5}Björn Hein is with the Robotics and Autonomous Systems Research Group, Karlsruhe University of Applied Science (HKA), 76133 Karlsruhe, Germany (e-mail: bjoern.hein@h-ka.de). \IEEEauthorrefmark{6}Hubert Zangl is with the Institute of Smart System Technologies, Alpen-Adria-Universität Klagenfurt, 9020 Klagenfurt, Austria..}
}

\maketitle

\begin{abstract}

Soft robotics are considered one of the most promising approaches towards fully collaborative robotic devices. Soft robotic systems are intrinsically safe due to their compliant nature. Using additive fabrication for the development of soft capacitive sensors, enables high flexibility and individualization capabilities in terms of design and material properties. In this work, we outline the sensorization of stretchable capacitive sensors for proximity and tactile detection. This sensor will represent an essential component of a soft robotic finger in future work. While the functional principle has already been shown previously, here we explore the design space further and perform more in depth test of the influences of the strain on the tactile measurements. The capacitive pad's sensitivity is evaluated by applying normal force on each sensor, where the applied force is ranged between  \SI{1}{\newton} and \SI{16}{\newton}, with resultant capacitive change of the four tactile sensors between \SI{1}{\pico\farad} and \SI{60}{\pico\farad}. The capacitive pad's proximity sensor is tested using five different materials, with proximity range of \SI{20}{\milli\meter}, with change in capacitance between \SI{0.1}{\pico\farad} and \SI{2.4}{\pico\farad}. An essential aspect of soft robotics is that also the sensor may be subject to substantial deformations. We demonstrate that our proposed sensor design can withstand large strains of more than 35\% while the sensitivity towards sensing normal forces does not significantly change. This demonstrates that the proposed sensor design will be suitable for various soft robotics applications, where large deformations may occur. 

\end{abstract}


\begin{figure}[!h]
    \centering
    \footnotesize
    \includegraphics[width=0.84\linewidth]{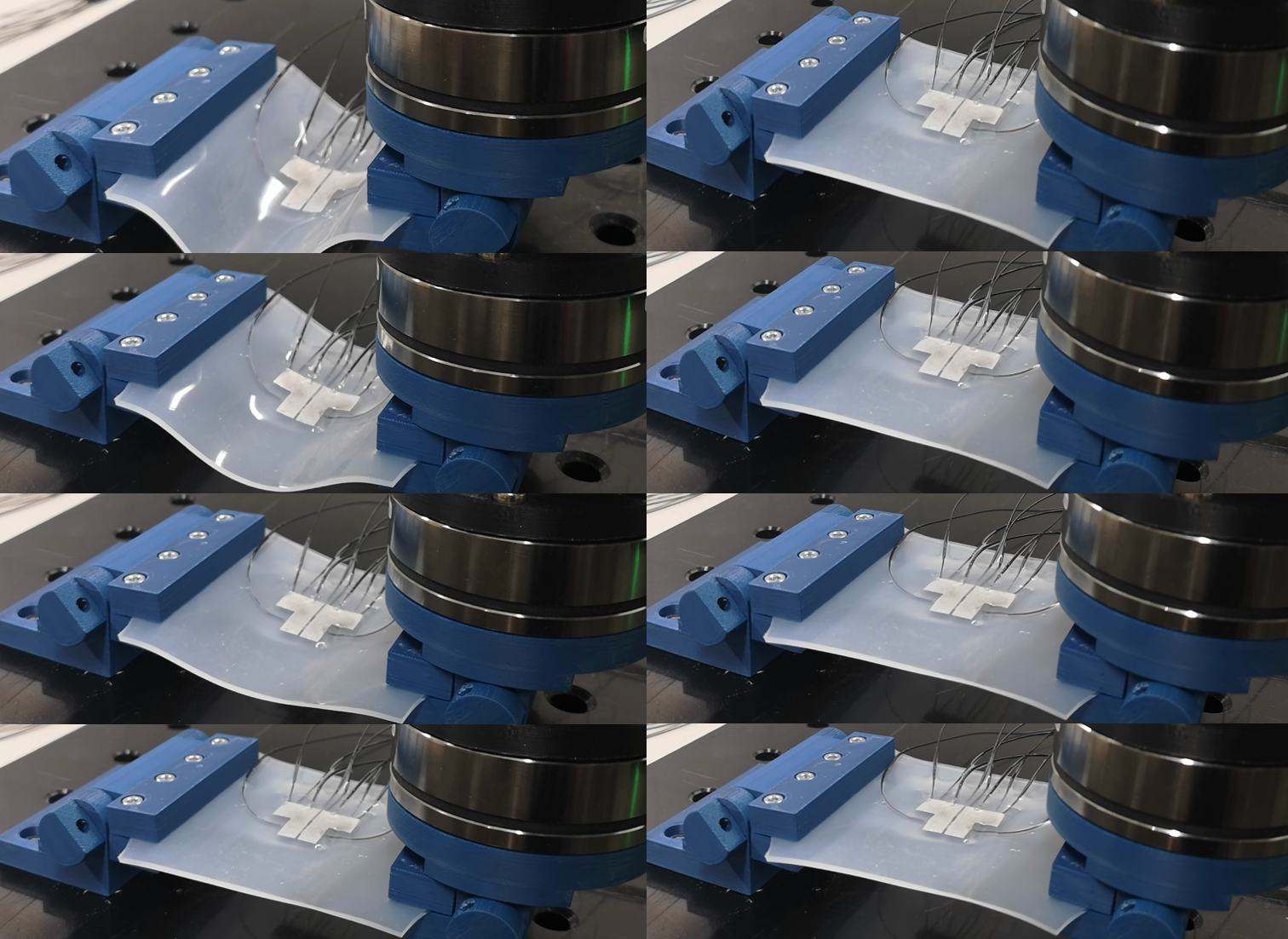}
    \caption{The capacitive pad under strain test.}
    \label{fig:intro}
\end{figure}

\section{Introduction}
As robots are entering the areas of daily life, robot haptics \cite{Culbertson_2018} and grasping \cite{Zhou2017, Liu2018} for example, for social interactions with robots \cite{Springer_Handbook}, become crucial system aspects and it is even more important to assure a safe human-robot interaction \cite{Nguyen2018} and collaboration. 

While rigid robot systems require complex and restrictive control to ensure safety in interaction, soft robot systems are compliant by default. This advantage promotes the use of soft systems in human-robot-interaction scenarios and for handling sensitive objects.

We observe a paradigm shift from all-rigid systems towards compliant and adaptable robotic systems, which are considered the future of robotic abilities \cite{Laschi2016}, enabling novel ways for robots to interact with their environment and with humans \cite{Wang2019}. 

Integrating sensing elements (compare Fig.~\ref{fig:intro} which shows an exemplary setup for strain evaluation of the presented sensors) into the soft robotic systems is crucial for their accurate control and to collect information about their environment. Such sensors can provide proprioception to determine the system state \cite{Tapia2020} as well as exteroception to perceive the environment. While different sensing principles can be considered, capacitive sensing presents one of the most suitable technologies for integrating into soft structures due to its ease in fabrication and its ruggedness.

The manufacturing of soft devices also is becoming more practicable and highly scalable utilizing novel manufacturing processes such as multi-material additive manufacturing. For instance, flexible and stretchable conductors such as liquid metal (Galinstan), Fig.~\ref{fig:intro} or Nanowire/Polydimethylsiloxane push the sensing technologies' limits and integration capabilities.

Inspired by nature, combined sensing modalities are repeatedly presented as artificial sensor skin \cite{Ge2019} covering soft robots’ fingers \cite{Truby2019,escaida_navarro_model-based_2020} as well as complete hands \cite{Homberg2019}.

Moreover, integrated sensors can also support high-level tasks, such as delicate manipulation by differentiated haptics \cite{Hawkes2018} and classification \cite{Chin2019} and active categorization of objects as a crucial capability for interaction \cite{Culbertson2018}. These sensors can further be used for material classification \cite{Ding2018} and to determine other object properties such as heat, surface roughness, etc. Accordingly, in this work, we present a multi-layer stretchable capacitive pad for proximity and tactile sensing in terms of design, fabrication, and evaluation due to force and stretching. We contribute to state of the art with sensor design and measurement unit, which enable capturing multi proximity and tactile events. An elaborated configuration prevents any interference in the tactile measurement due to approaching objects and still builds up on simple design.

In this work, an extension of the previous proceeding paper \cite{i2mtc_conf} is carried out, where further experiments are conducted regarding the tactile sensing, in addition to proximity sensing analysis.The presented capacitive pad includes two main sensing layers, tactile sensing layer covered with proximity sensing one. The pad has promising use in the tactile-based robotic application, where handling delicate objects with the needed force is needed. Also, this capacitive sensor can provide information about the behavior of the applied force like normal or shear forces; using the current design for more sophisticated multi-layers sensor. In addition to detect the status of the handled object, like slipping from the gripping action. On the other hand, the tactile sensing layer can be utilized in health monitoring applications in which pressure is applied on the human body, like creating heat-map of the pressure between a prosthetic implant and the body part, in order to monitor the force distribution in the area and how comfortable that implant is.
In regard to the proximity part, the provided proof of concept shows how different materials can be identified based on their electrical permittivity values. This can provide the robot with more information about the external environment and how to adjust the needed gripping force to deal with different objects. Also, this sensing technique gives an estimated distance from the object and the surrounded objects, where this can be utilized in more accurate positioning of the robotic gripper for handling.
In the next section, we give an overview of the literature related to fabrication and capabilities of capacitive sensors using different technologies, in addition to the sensor exploitation in robotics. In Section \ref{sec:SystemDescription}, we show the capacitive measurement unit used in this work with its technical details and interface with the pad. The section also presents the multi-layer pad design and fabrication, also the evaluation setup used to analyse the sensor through different experiments. Then in section IV, we discuss the evaluation steps and results of the sensor, where a robotic arm is used to perform the experiments. Finally, in Section V, we provide concluding remarks and future perspectives for our line of work.

\section{Related Work}
\label{sec:RelatedWork}
Capacitive sensors, in general, are based on electrically conductive layers. In the simplest configuration, one such conductive structure is already sufficient to generate a capacitance reading. Capacitive sensors are consequently comparably easy to be fabricated and perfectly suitable for retro-fitting of existing systems. Additionally, they can be used in different modes (shielding and coupling) as well as for different applications such as proximity sensing, especially for pre-shaping \cite{Navarro2016}, object detection, material classification, and tactile sensing. One advantageous property is that conductive structures that fulfill both purposes, proximity and tactile sensing, can easily be integrated into one design at the same time.

Silicone-based, rigid, devices have been shown in a multitude of previous publications~\cite{Driver_17, i2mtc_org, Versatile_21}. Chen et al. developed a capacitive sensor based on Carbon Nanotubes with a dynamic range of $r_{dyn} = \SI{5}{\newton}$ \cite{Chen2017}. \cite{Zhang2013} present a system which is capable of multi-directional force measurement with sensitivities of $s = \SI{0.45}{\milli\volt\per\newton}$ in x- and y-directions as well as $s = \SI{0.16}{\milli\volt\per\newton}$ in normal direction.

This paper presents a stretchable capacitive pad for force sensing. Comparing with related work \cite{Xie_22}, the sensor includes rigid part, magnet, which limits the use for more flexible and stretchable applications.

The stretchability of the presented pad is considered an advantage aspect for wearable devices and applications comparing with only flexible sensors; a tri-axial force measurement setup of capacitive sensors employing a flexible PCB embedded in silicone has already been shown \cite{Somlor2015}, and also a capacitive sensor array for directed force measurements based on ferroelectric polymers has been presented in related work \cite{Ho2010}. 

Flexible capacitive tactile sensors with high response time (i.e. bandwidth and measurement frequency) and sensitivity $\Delta C/C^\circ = s = \SI{0.815}{\per\kilo\pascal}$ as well as dynamic range (up to rdyn = \SI{50}{\N}) have as well been developed \cite{Li2016}. PDMS-based devices with a sensitivity of $s = \SI{0.91}{\per\kilo\pascal}$ \cite{Viry2014} are also part of recent research. A capacitive force sensor based on PDMS film is presented in \cite{El_Molla2016}, which is integrated on a flexible substrate provides a sensitivity of \SI{3}{\pico\farad\per\newton} However, PDMS is a brittle material and not suitable for stretching. In \cite{Rana_Axaykumar}, a capacitive tactile sensor with high sensitivity is presented using doped silicone with nanoparticles. The sensor is able to sense low forces with sensitivity of \SI{3}{\milli\newton}.

The functional principle and a preliminary integration of capacitive sensors into a soft finger has already been presented by \cite{escaida_navarro_model-based_2020} and is the basis of the present work. In this work, in turn, the screen-printing fabrication principle presented in \cite{NagelsDeferme2018} was used. These sensors are applied into manipulators for gesture sensing~\cite{Gesture_20}.

An analysis of temperature, water and force influence on stretchable liquid metal has been given in recent works \cite{Zikulnig_Highly_2020}, so that here we add an analysis of the stretching (force) influence on the devices. In this work, we focus on investigating the influence of stretching on proximity and tactile measurements. Furthermore, this sensor can be extended to measure different points for multi-touch sensing applications~\cite{Multitouch_22}, also for multi-axial force sensing~\cite{Triaxis_22}.

\section{System Description}
\label{sec:SystemDescription}

\subsection{Capacitive Measurement Unit and Sensing Principle}
\begin{figure}
    \centering
    \footnotesize
    \includesvg[width=0.7\linewidth]{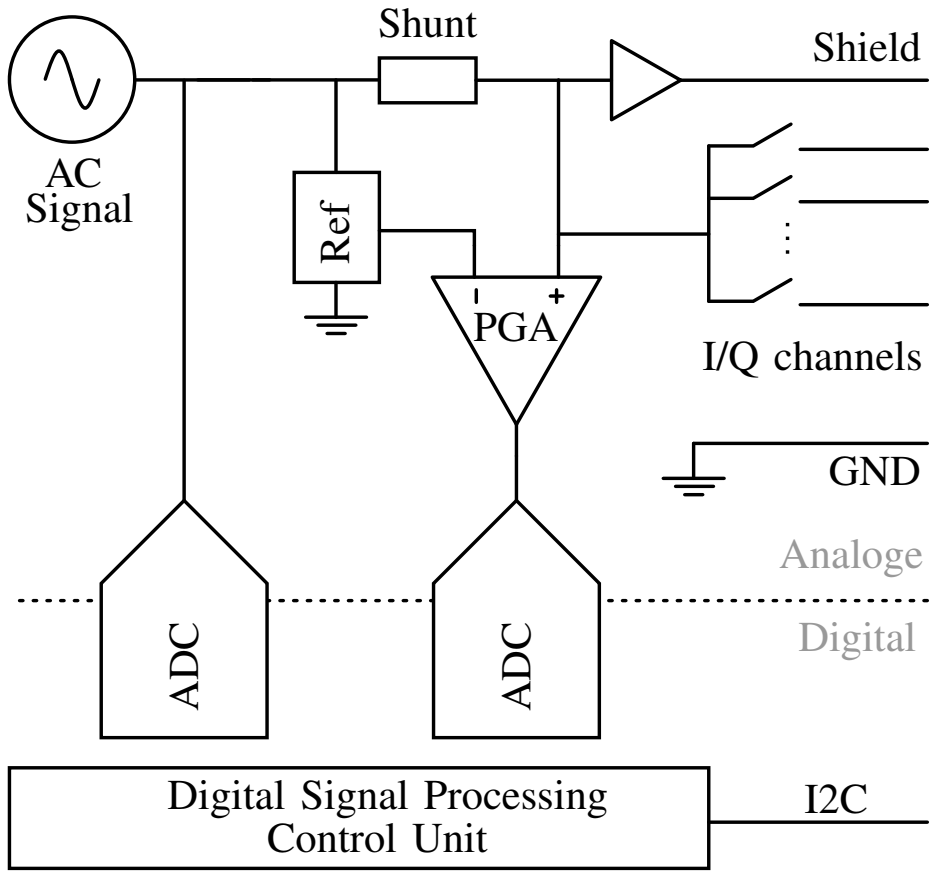}
    \caption{Simplified schematic of the capacitive measurement unit. The use of a shield allows to make more robust measurements in proximity mode by reducing the
    influence of conductive elements behind the sensing electrode.}
    \label{fig:sensor_schematic}
\end{figure}

\begin{figure}
    \centering
    \footnotesize
    \includesvg[width=0.85\linewidth]{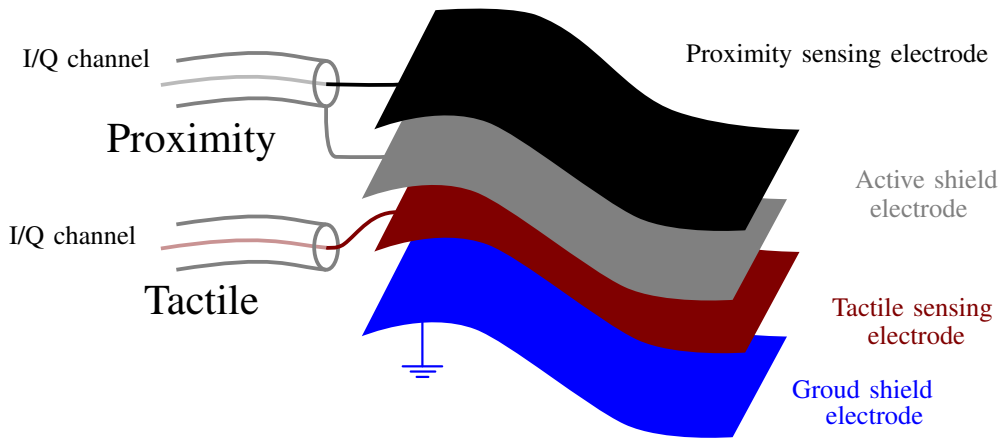}
    \caption{Proximity and tactile electrode configuration. Proximity Sensing (black) and active shield electrode (gray). Tactile sensing (wine-red) and ground shield electrode (blue) for the tactile measurement. Both connected over coaxial cable to a IQ-channels.}
    \label{fig:electrodes_connection}
\end{figure}

The utilized Capacitive Measurement Unit was developed at the Karlsruhe Institute of Technology (KIT) and it is an enhanced version of the unit described in \cite{alagi_versatile_2016}, featuring a measurement resolution up-to $r= \SI{50}{fF}$ and data rate up-to $d_r = \SI{400}{Hz}$. The measurement unit supports $8$ sensors with active shielding and performs in-phase-quadrature (IQ) measurement providing amplitude and phase measurement in both single-ended and differential mode per sensor sequentially. Fig.~\ref{fig:sensor_schematic} shows a simplified functional schematic of the unit.
In this work, we conducted the measurements in single-ended mode with an exciter frequency about $f_{exc} = \SI{81}{kHz}$. The IQ-channels are utilized for the proximity and tactile measurement. As Fig.~\ref{fig:electrodes_connection} shows, each measurement requires a certain number of electrodes: Sensing (black) and active shield electrode (gray) connected over coaxial cable and sensing (red) and ground shield electrode (blue) for the tactile measurement. The active shield electrode (gray) increases the immunity of the proximity measurement and eliminates the proximity measurement influences on the tactile measurement.

The generic formula describing the physics of a parallel plate capacitor is given by

\begin{equation}
\label{eq:ParallelPlate}
    C=\varepsilon_r\varepsilon_0\tfrac{A}{d}
\end{equation}
where $A$ and $d$ are the overlapping area and distance between the plates respectively - this formula is simplified and highly idealized. However, it is of great help to understand the sensor behavior in terms of proximity and tactile measurements and how the mechanical deformation influences the sensor pad and its capacitance behaviour.

 \par Especially in mutual capacitance mode, the proximity behaviour can be classified into two categories as mentioned above: coupling and shielding. In coupling mode, an approaching object would bundle electric field lines and increase the capacitance reading. In shielding mode (this is usually seen for an object farther away from the sensor), the field lines are deduced from the electrodes and grounded through the object so that a decrease in the capacitance reading results. Generally, in case the object is non-conductive, the object with higher relative dielectricity constant $\varepsilon_r$ will cause higher change in the capacitance.
A force acting on the pad compresses the material between the tactile electrodes and thus increases the capacitance between them. Stretching the sensor pad causes both increasing the sensing electrode area and decreasing the pad thickness and thus decreasing the distance between the electrodes.

\subsection{Capacitive Sensors Design and Fabrication}
The measurement principle is based on the interaction of objects or human body parts with the electric field generated by the sensor. The interaction can take place in two basic settings: either a proximity setting where an object or human body part approaches the sensor and influences its electric field lines; or a force (tactile) setting where the distance between sensing electrodes is changed through deformation by, for example, force application. The sensor front-end can be operated in either single-ended or differential measurement mode (see also \cite{Luo2012, Baxter1997}). The single-ended measurement mode is also called self-capacitance mode and refers to the measurement of the capacitance between a transmitter electrode and distant ground. An excitation signal at a certain frequency is applied to the transmitter electrode. Capacitive sensing electrodes are comparably easy to fabricate from a variety of different materials (see also (\cite{FALLER2018, Faller2016}), can be made very small, very robust, but also compliant and stretchable when fabricated on a proper substrate (compare \cite{escaida_navarro_model-based_2020}).

\begin{figure}
\centering
\includegraphics[width=\linewidth]{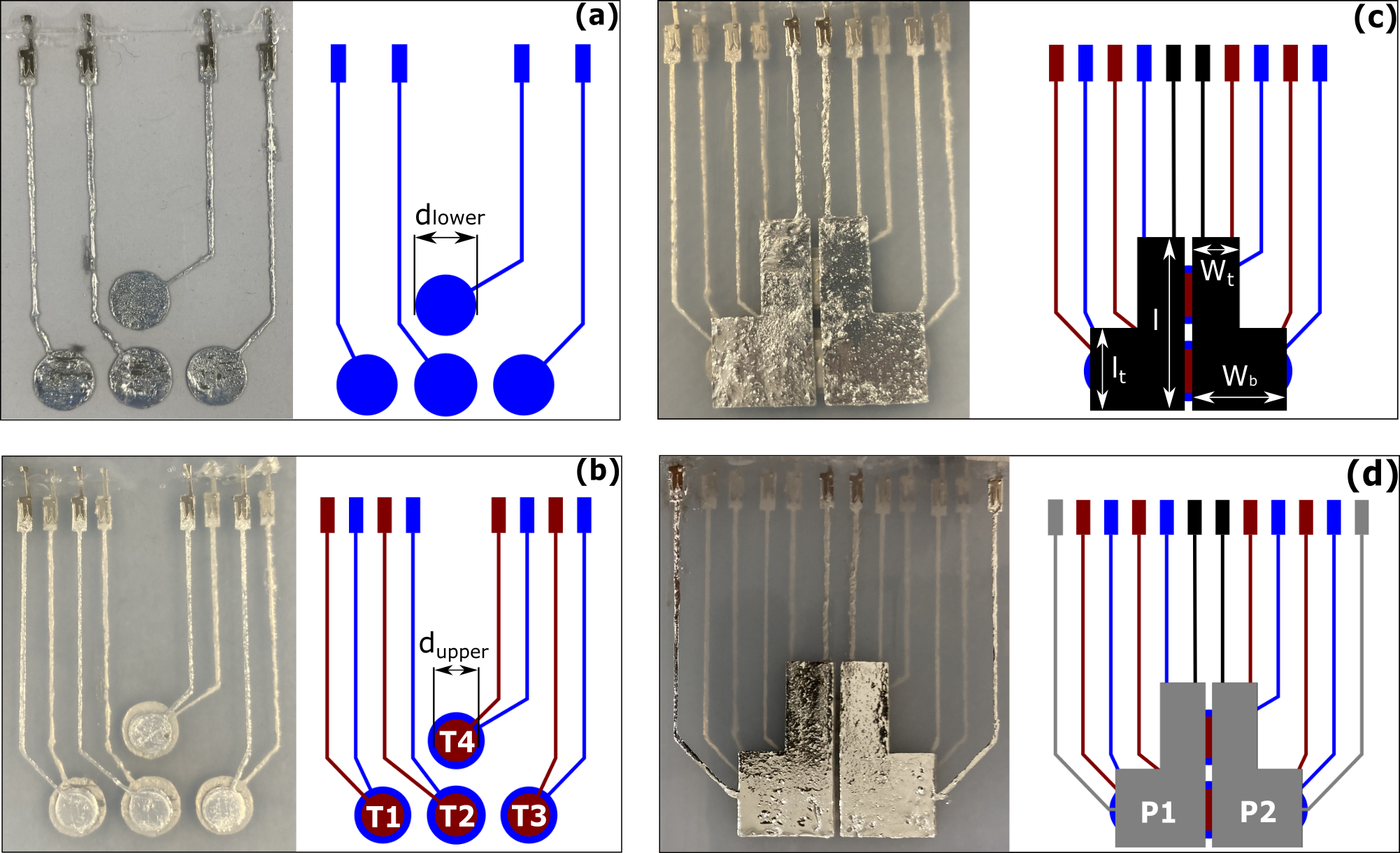}
\caption{Capacitive sensor design and fabrication process. This figure shows the digital design of each layer's mask and its corresponding Galinstan fabrication, where in a) the lower layer of the force sensing electrodes, b) the superposition of the lower and upper layers of the force sensing electrodes (forms four tactile sensors T1 to T4), c) the superposition of the fully-integrated force sensor and the lower layer of the proximity sensor, d) the upper layer of the proximity sensor (forms two proximity sensors P1 and P2).}
\label{fig: cap_fabrication_small}
\end{figure}

For the present work, a four-layers electrode structure is designed with a two-layers force (tactile) sensing structure below another two-layers structure which is used for proximity detection. The force sensing structure is composed of two superposed circular electrodes with a diameter of $d_{upper} = \SI{6}{mm}$ for the upper electrodes and $d_{lower} = \SI{8}{mm}$ for the below electrodes. The proximity sensing uppermost layers of electrodes share the same dimensions with a bottom width of $wb = \SI{13}{mm}$, a top width of $wt = \SI{6.5}{mm}$ and a length of $l = \SI{23.5}{mm}$. The tapering of the electrode is at $lt = \SI{11}{mm}$ for the fingertip, see Fig.~\ref{fig: cap_fabrication_small}.

The idea behind this multi-layer structure is to get a compact design where different types of sensors are integrated together. One of the applications of the proximity sensor is to identify situations when no object is present as required for the online re-calibration approach for the normal force sensing as described above. Also, to get extra information about the external object and its acting force, like how far is that object from the force sensor under the proximity layer, and what type of material of that object could be. 
Besides, the design can of course also be used in two separate sections according to the need and application, where the pad includes only the tactile sensors; Fig.4(a) and (b) only. Also, if the application is not tactile-based, then the pad will have only the proximity sensors; Fig.4(c) and (d).   Nevertheless, our investigations show that both sensor approaches can be used under various and large strain of the setup.

The molded bottom layer is established using a room temperature vulcanizing (RTV) silicone (Dragon Skin 10 fast) with a hardness of 10 Shore A, and permittivity about $\SI{3.6}{F/m}$, \cite{polym13111831}. Embedded in such a substrate, the sensors remain fully stretchable. Dragon Skin solidifies at room temperature in $t_{cure} \approx \SI{75}{\minute}$; then, the liquid conductive Galinstan (gallium-indium-tin) traces, establishing the sensing electrodes, are applied over masks, printed using Desktop Sign Maker machine, onto the bottom layer. Both, the bottom and first conductive layer are subsequently covered with another Dragon Skin sealing layer. The same procedure is carried out for the third and fourth layer. The Galinstan was purchased at Strategic Elements. 

\begin{figure}
 \centering
 \includegraphics[width=\linewidth]{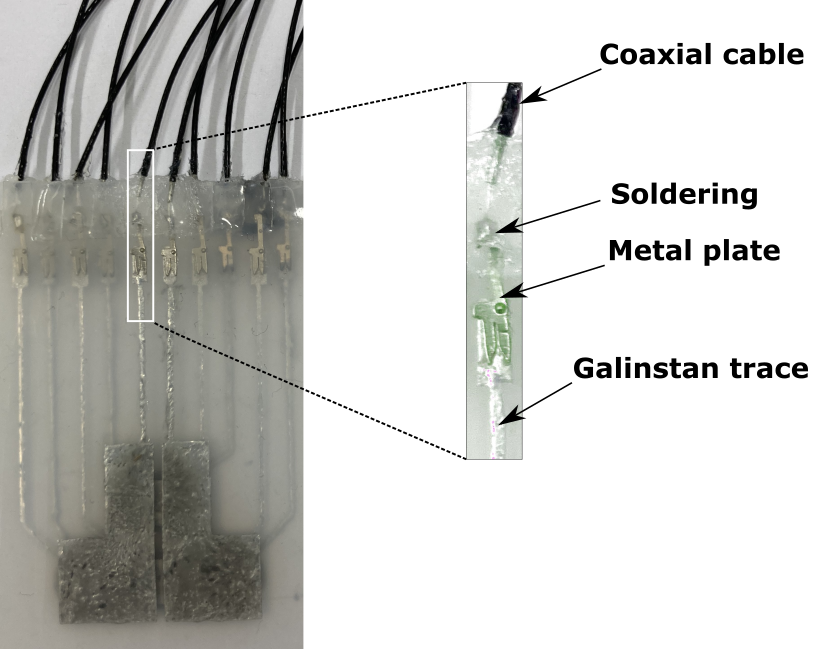}
 \caption{Wiring the pad. Each electrode is connected to the measurement unit with a coaxial cable with active and passive shielding (ground) for proximity and tactile electrode, respectively. Small metal plates intruded into the Galinstan tracks act as a terminal where the inner coaxial cable is soldered. Since each track has its own coaxial cable, the connection influence on stretching is reduced.}
 \label{fig: wiring}
 \end{figure}

The masks used in this screen-printing process are designed using Inkscape software, to form the conductive Galinstan traces and patterns. Fig.~\ref{fig: cap_fabrication_small} shows the tactile sensing layers at the bottom of the sensor structure, followed by the proximity sensing layers to the top. The combined four layers represent the overall sensor. The flexible traces are connected to the coaxial cable through small flat metal plates, Fig.~\ref{fig: wiring}.

\subsection{Evaluation Setup}
\begin{figure}
\centering
\includegraphics[width=\linewidth]{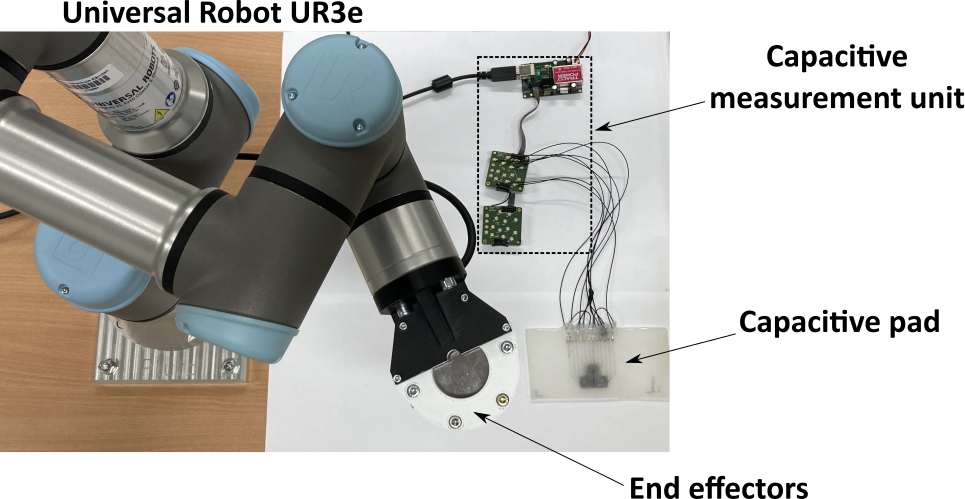}
\caption{The evaluation setup in topview.}
\label{fig: evalSetp}
\end{figure}

\begin{figure}
\centering
\includegraphics[width=\linewidth]{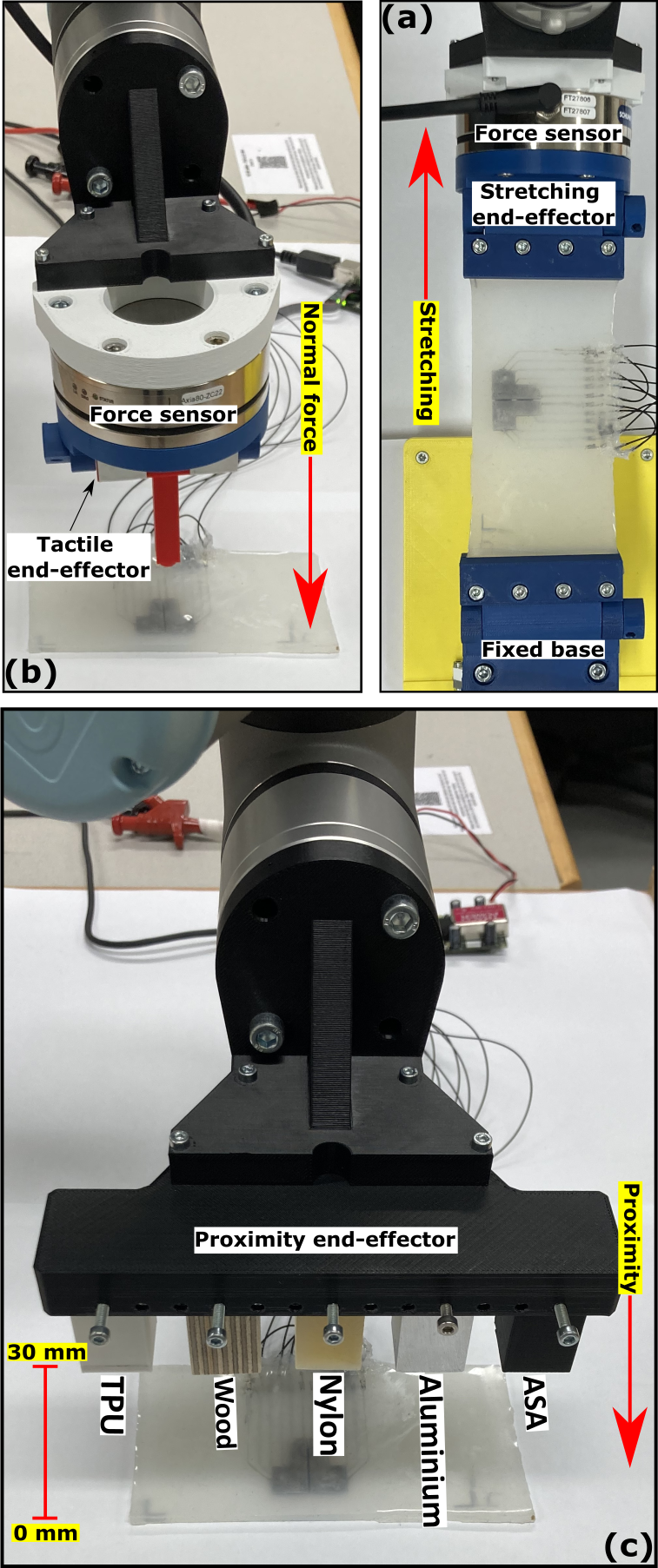}
\caption{Robot end-effectors used in the experiments. This figure shows the assembled robot end-effectors and their use in each experiment, where in a) the stretching end-effector works as a holder of the capacitive pad so that the robot applies force horizontally leading to longitudinal deformation of the pad, b) shows the tactile end-effector pointing into the pad so that the robot applies normal force leading to cross-sectional deformation of the tactile sensors, c) the proximity end-effector holds the testing samples 30 mm away from the proximity sensor so that the robot moves one sample at a time towards the sensor.}
\label{fig: endEffectors}
\end{figure}

The experimental setup of this work mainly consists of two parts: first, the capacitive pad and its capacitive measurement unit. Second, the Universal Robot UR3e manipulator arm and different end-effector setups (Fig.~\ref{fig: evalSetp}). The sensor is tested and analyzed through three experiments, including strain, tactile, and proximity tests. Each experiment is conducted at two modes (static and dynamic), and uses a different end-effector setup (see Fig.~\ref{fig: endEffectors}).

These end-effector setups are 3D-printed with Acrylonitrile Styrene Acrylate (ASA) material using a Stratasys printer. For the strain and tactile experiments, the printed end-effector setups are attached to SCHUNK-AXIA80 force sensor, such that the robot applies horizontal force for stretching and normal force for the tactile sensing. 
On the other hand, the proximity test is achieved using five material samples, where each sample approaches the proximity sensor vertically using the robotic arm.
The capacitive and force values are recorded simultaneously over a sequence of steps (details are explained later in Sec.~\ref{sec:res}) applied by the robot for further analysis and visualizing.

\section{Results and Discussion}\label{sec:res}
As mentioned earlier, three experiments are carried out. The robot arm applies the required action, whether it is vertical or horizontal displacement, over several steps (for the static mode) or at different speeds (for the dynamic mode) as detailed in the individual subsections. During the experiments, the end-effector setups were replaced accordingly.

\subsection{Strain test}

In this experiment, the whole sensing pad, \SI{130}{\milli\meter}, is stretched for a distance of $d_s = \SI{50}{\milli\meter}$. Starting from the rest position where the robot holds the sensing pad at its default length (see Fig.~\ref{fig: endEffectors}a). At this point, the strain distance, force, and the capacitance values of the four tactile sensors and the two proximity sensors are recorded. The robot starts its horizontal movement such that the pad is being stretched at $d_{step}= \SI{5}{mm}$ per step. Similar evaluation is done in \cite{Atalay_Ozgur} with higher sensitivity, where \SI{18.6}{\pico\farad} is measured at \SI{100}{\kilo\pascal}. Also, in \cite{El_Molla2016}, the sensor provides \SI{5.6 }{\pico\farad} at force of \SI{1}{\newton}; five times more sensitive than the current pad. Accordingly, modifying the pad's design in terms of dielectric thickness and electrode's area will change the pad's sensitivity to the applied force or the needed application.

\begin{figure}[h!]
\centering

\includegraphics[width=\linewidth]{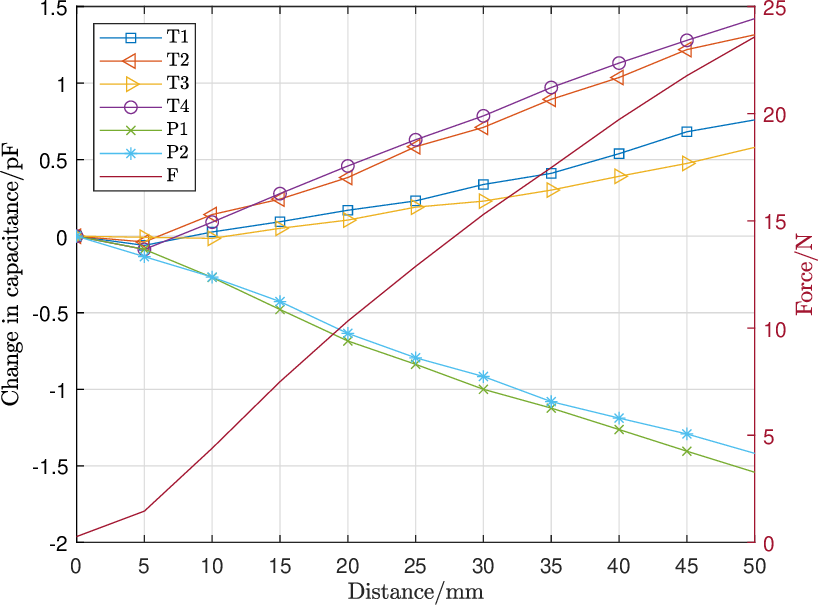}
\caption{Capacitance change of proximity and tactile sensing pads due to stretching in one direction. Mean capacitance change of $95$ values and the stretching force are plotted over the resulted stretching distance.}

\label{fig: streCvsD}
\end{figure}

As shown in Fig.~\ref{fig: streCvsD}, the change in the capacitance versus the applied stretching distance shows a linear behavior for both, the tactile (T1 to T4) and proximity sensors (P1 and P2). 

Starting from the first step, going from $d_{s_0} = \SI{0}{\milli\meter}$ to $d_{s_1} = \SI{5}{\milli\meter}$, at force of $F_1=\SI{1.46}{\newton}$, both sensors’ categories start behaving in opposite linear way. On the other hand, both categories share similar behavior before applying the first stretching step. This can be noticed in Fig.~\ref{fig: streCvsD}, between $d_{s_0} = \SI{0}{\milli\meter}$ and $d_{s_1} = \SI{5}{\milli\meter}$, before the force changes its positive linear slope. This can be explained by the sudden increasing tension needed to deform the capacitive pad.  After exceeding this threshold, a noticeable deformation appears at every applying stretching step.

During this test, an uniaxial tensile test is applied to the pad. This leads to a decrease in the thickness of the pad, in other words, the distance between the capacitive layers. According to the parallel plate capacitor formula, this decrease in the thickness, which is represented in $d$, will increase the capacitance $C$. As shown in Fig.~\ref{fig: streCvsD}, the tactile sensors, T1 to T4, show a linear increase in their capacitance over increasing the stretching distance. 

Furthermore, the sensors T1 and T3 have less capacitance change than the sensors T2 and T4. This can be explained through the position of these sensors with respect to the applied stress, where the far sensors from the center, T1 and T3, experience less stress than the centered sensors, T2 and T4. Since the stress is higher in the center of the pad, this results in more compression in the thickness, less $d$, which provides higher change in $C$. On the other hand, the stress is less towards both ends of the pad, which results in higher $d$ than the previous scenario, which leads to less change in $C$.

For the proximity sensors P1 and P2, they show decreasing in capacitance over the stretching distance which is due to two combined effects. First, during the uniaxial tensile test, the increase in the length of the pad is compensated with decreasing in its width, which shrinks the inner area. In this case, it is the proximity sensor area, that leads to less change in $C$. Second, while stretching the pad, the distance between the traces and the soldering pads of the proximity electrodes (gray) and the ones of the tactile electrodes (red and blue) increases and thus the capacitive coupling decreases (the traces are orthogonal to the stretching direction). During the proximity measurement the electrical state of the traces red and blue is floating and grounded respectively.

\subsection{Tactile test}

The behavior of the tactile sensors is tested using 3D-printed hemisphere pointer ($\SI{10}{\milli\meter}$ diameter), as shown in Fig.~\ref{fig: endEffectors}(b). In this experiment, the robot applies normal force on each tactile sensor in two scenarios: static indentation and time-varying, i.e.\ dynamic indentation. Furthermore, the experiments are carried out in different strain conditions of the whole pad.

\subsubsection{Static normal force}
\begin{figure}[h!]
\centering
\includegraphics[width=\linewidth]{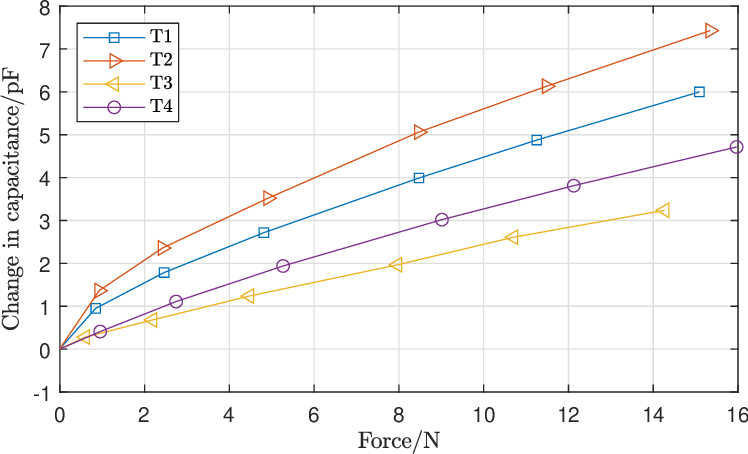}
\caption{Tactile sensor response of all pads to normal force. Mean capacitance change of $95$ values for each force step is represented.}
\label{fig: tact_CvsF}
\end{figure}

In this mode, the robot applies the normal force over six steps, where the end-effector is moved in the negative z-direction by $d_{z} = \SI{0.5}{\milli\meter}$ per step, as indicated by the red arrow in Fig.~\ref{fig: endEffectors}(b). In terms of results, Fig.~\ref{fig: tact_CvsF} shows an increase in the capacitance over the applied force without straining the pad, this is also shown in the box plot of the tactile sensor T1 (see Fig. \ref{fig: boxplot}). When the pad is at rest position, its dimensions are constant. Once the tensile force starts deforming the pad along its vertical axis, Fig.~\ref{fig: endEffectors}(a), the substrate material starts accumulating tension gradually without significantly changing the pad’s and the Galinstan electrodes’ dimensions. At stretching force of 5 N, the change becomes large enough to deform the electrodes’ and the thickness of the dielectric. This force value can be lower or higher at different pad’s thickness and different Shore hardness value of silicone.

The four sensors have different behaviours due to variations in the fabrication process, including inhomogeneous distribution of the silicone and the thickness of the Galinstan layers. Further investigations are planned to determine these influences in future work.

\begin{figure}[h!]
\centering
\includegraphics[width=\linewidth]{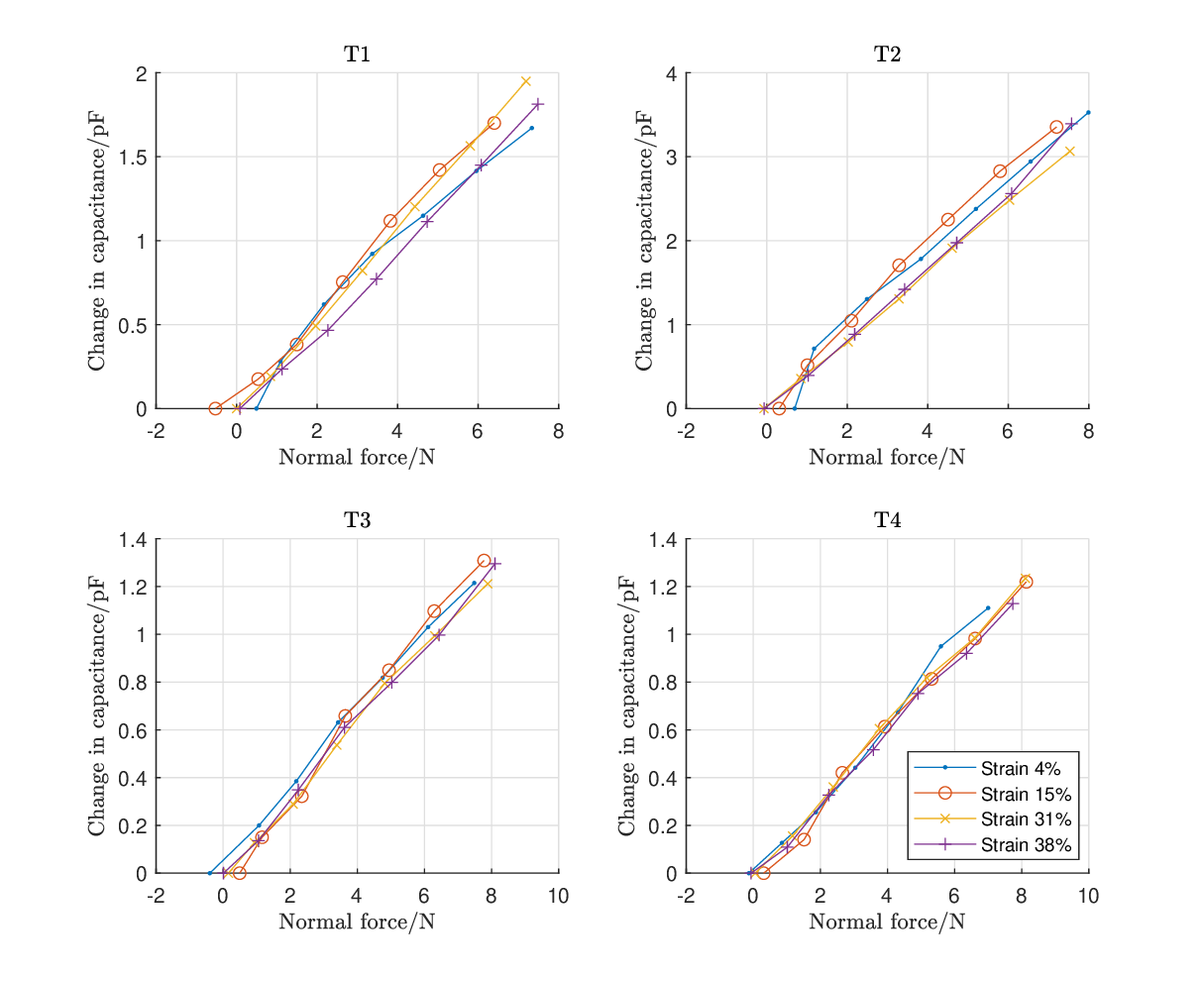}
\caption{Capacitance change of the tactile sensors under different strains are investigated over static normal force values. Mean capacitance change of 140 values for different strains are plotted over the resulted normal forces.}
\label{fig: tact_stat_FVsC_atDis}
\end{figure}

In the next experiment, the end-effector applies six steps of normal force on each tactile sensor at different strain values (see Fig.~\ref{fig: tact_stat_FVsC_atDis}). Here, a 3D-printed cylindrical pointer is used ($\SI{10}{\milli\meter}$ diameter) instead of a spherical one. Also, the experiment is carried out at smaller step values ($d_{z} = \SI{0.25}{\milli\meter}$ per step). Fig.~\ref{fig: tact_stat_FVsC_atDis} shows the relation between the applied normal force and the capacitive change with respect to the baseline value for the strain condition for each tactile sensor at various strain values. In this figure, each sensor shows linear capacitive changes at different strain values (4-38\%), over the applied normal forces. This leads to the conclusion that the sensitivity of each sensor is relatively constant under mechanical distortions (strain with normal force). On the other hand, the sensors differ from each other in terms of sensitivity due to variations in the fabrication process, as mentioned above (see Fig.~\ref{fig: tact_CvsF}).

The main idea is that the sensor could be used for normal force measurements even when it gets stretched, e.g. in order to be applied on a curved surface in health care/soft robotics applications, where the carrier may be deformed. The changed strain will lead to a change offset, yet this can easily be re-calibrated any time when it is known that no contact is present. This is comparatively easy to achieve also during the final application of the sensor. However, a re-calibration of the sensitivity would require to apply a known force, which is rather difficult in the final application of the sensors. Therefore, it is crucial to keep accurate sensing of the acting forces under different strain and deformation conditions. This provides consistency in monitoring an application, especially when the applied deformations can’t be expected exactly.

On the application level, a deformation of the pad will case changes on the sensor's output. This can be addressed as follows, when a static re-calibration of an offset introduced due to strain is insufficient, a compensation of the cross-sensitivity towards strain can also be achieved by using additional strain sensors, e.g. piezoresistive sensors. However, this also require to know the sensitivity towards strain and that the relation is also repeatable and stable as is shown in the experiments.

\subsubsection{Dynamic normal force}
\begin{figure}[h!]
\centering
\includegraphics[width=\linewidth]{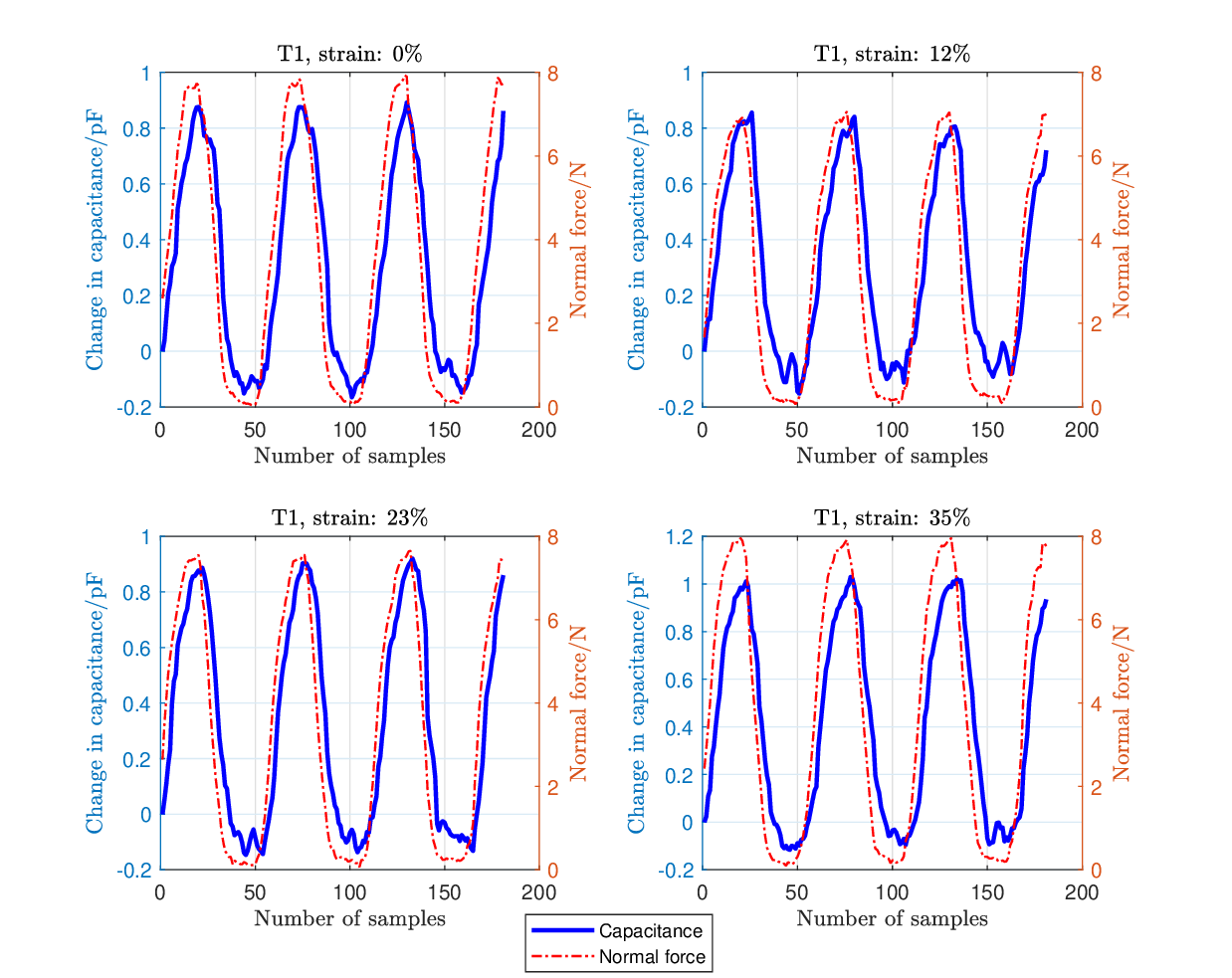}
\caption{The capacitive change of sensor T1 under dynamic normal force with speed of $\SI{50}{\milli\meter/\second}$ at varying strain.}
\label{fig: tact_dyn_FC}
\end{figure}

In this experiment, the tactile sensors are tested under dynamic normal force and varying strain values. Fig.~\ref{fig: tact_dyn_FC} shows the capacitive change of the sensor T1 under cyclic normal force with speed of $\SI{50}{\milli\meter/\second}$, at different strain values. The figure shows good matching between the capacitive and the force profiles at lower strain values. At higher strain values, 35\%, the capacitive change does not track the normal force profile accurately during releasing the force. This can be explained by the smaller separation between the sensor's electrodes $d$ due to the high strain in this case. Where the sensor has less physical space to receive the applied pressure. 

Also, the sensor shows similar peak-to-peak capacitive values at different strains (1.06, 1.01, 1.06, and 1.14 \SI{}{\pico\farad}, for the strains 0\%, 12\%, 23\%, and 35\%, respectively). Accordingly, the pad's sensitivity under dynamic force behaves similarly at different strain values. This can be applied at different speed values as shown in Table ~\ref{tab:tact_dyn}.

\begin{table}[ht]
\centering
\caption{Capacitive changes ($pF$) of sensor T1, at fixed normal force speeds.} \label{tab:tact_dyn}
\begin{tabular}[t]{lcccc}
\toprule
&{0\%}& {12\%} & {23\%} & {35\%} \\
\midrule
$\SI{50}{\milli\meter/\second}$ & 1.06 & 1.01    & 1.07     & 1.15 \\
$\SI{100}{\milli\meter/\second}$ & 1.05   & 0.85    & 1.01     & 1.13 \\
$\SI{300}{\milli\meter/\second}$ & 0.51   & 0.46    & 0.48     & 0.45 \\
$\SI{500}{\milli\meter/\second}$ & 0.18   & 0.21    & 0.19     & 0.20 \\
\bottomrule
\end{tabular}
\end{table}%

\begin{figure}[h!]
\centering
\includegraphics[width=\linewidth]{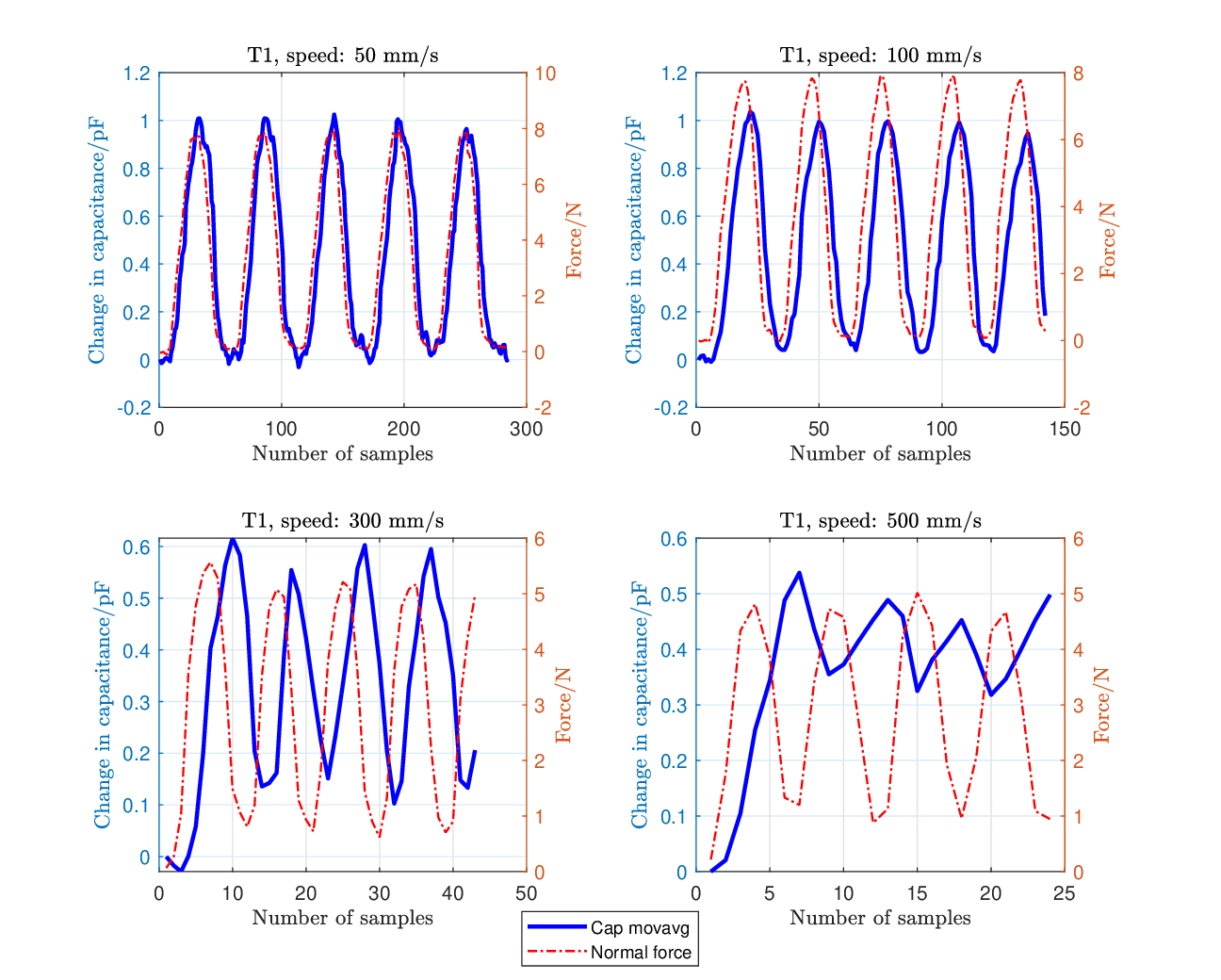}
\caption{The capacitive change of sensor T1 under strain of $\SI{5}{\milli\meter}$ at varying dynamic normal force speeds.}
\label{fig: tact_dyn_FC2}
\end{figure}

Fig.~\ref{fig: tact_dyn_FC2} shows different representation of the previous dynamic normal force experiment. Where the pad is fixed without strain, while the normal force speed is varying. As shown in the figure, with increasing the speed of the applied normal force, the capacitive change decreases gradually.
Furthermore, the peak-to-peak values of the capacitive change decreases accordingly, according to Table ~\ref{tab:tact_dyn}. This is due to the behaviour of the silicone elasticity. As the pad requires time to regain its original thickness, and this time becomes shorter while increasing the speed of the applied normal force keeping the pad at smaller thickness. Which in return decreases the available physical space between the electrodes to respond to the external pressure. This shows that the speed of the applied normal force has significant impact on the pad sensitivity comparing with the effect of the strain.

\subsubsection{Force estimation}
\begin{figure}[h!]
\centering
\includegraphics[width=\linewidth]{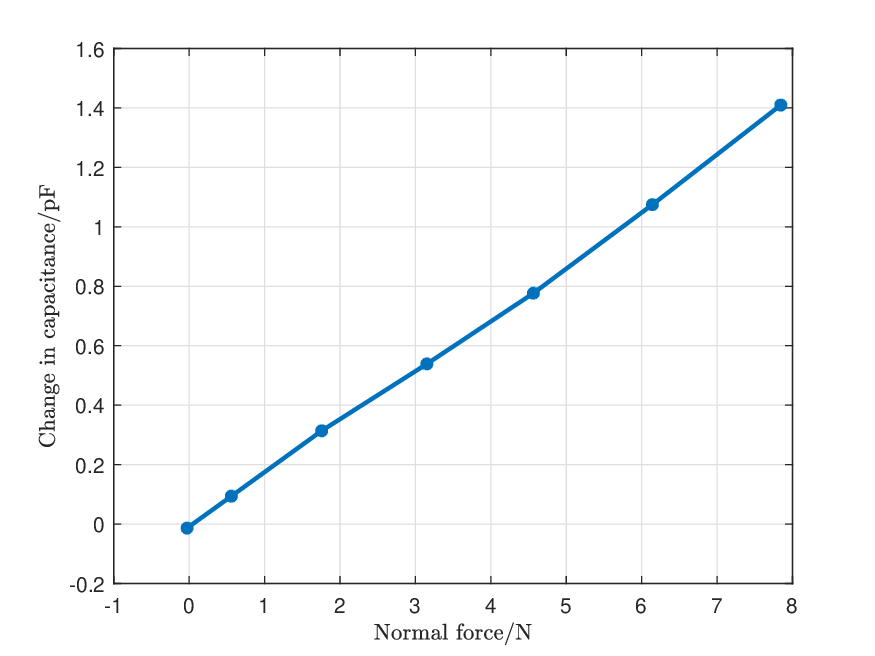}
\caption{Static-force experiment to obtain the sensitivity of the sensors under applied normal force.}
\label{fig: force-cap-linearGain}
\end{figure}

In order to use the capacitive pad in force-based applications, the obtained capacitive data is mapped to its corresponding force changes. To achieve this, the sensitivity obtained in a static-force experiment to estimate the normal force from the capacitance plot in both static and dynamic scenarios. The normal force versus change in capacitance has been taken from the experiment as shown in Fig.~\ref{fig: force-cap-linearGain}.

\begin{figure}[h!]
\centering 
\includegraphics[width=\linewidth]{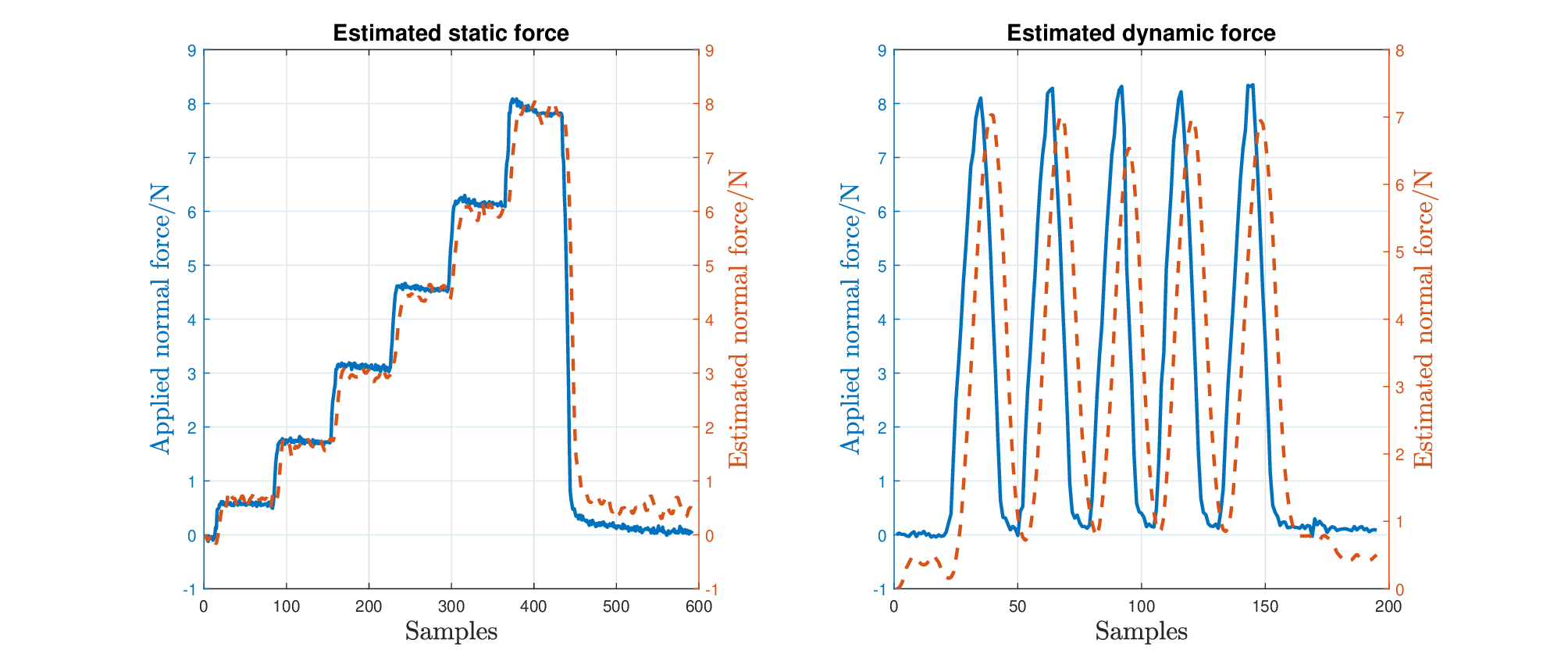}
\caption{The estimated static and dynamic forces after applying the obtained sensitivity.}
\label{fig: static-dynamic-estimatedForces}
\end{figure}

\begin{figure}[h!]
\centering

\includegraphics[width=\linewidth]{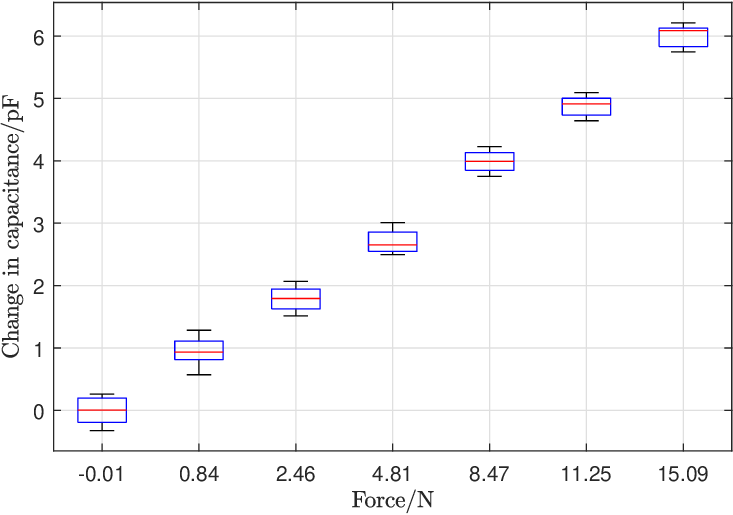}
\caption{Tactile sensor response of pad T1 to normal force. The capacitance change of $95$ readings at each force step presented in Box-plot showing: median (red line), Values between 25th and 75th percentile (blue box) and Minimum and Maximum value (lower and upper black line)}
\label{fig: boxplot}
\end{figure}

Accordingly, using the obtain gain from Fig.~\ref{fig: force-cap-linearGain}, the following estimates have been achieved in the static and the dynamic case, see Fig.~\ref{fig: static-dynamic-estimatedForces}.

\subsection{Proximity with different materials}
\begin{figure}[h!]
\centering
\includegraphics[width=\linewidth]{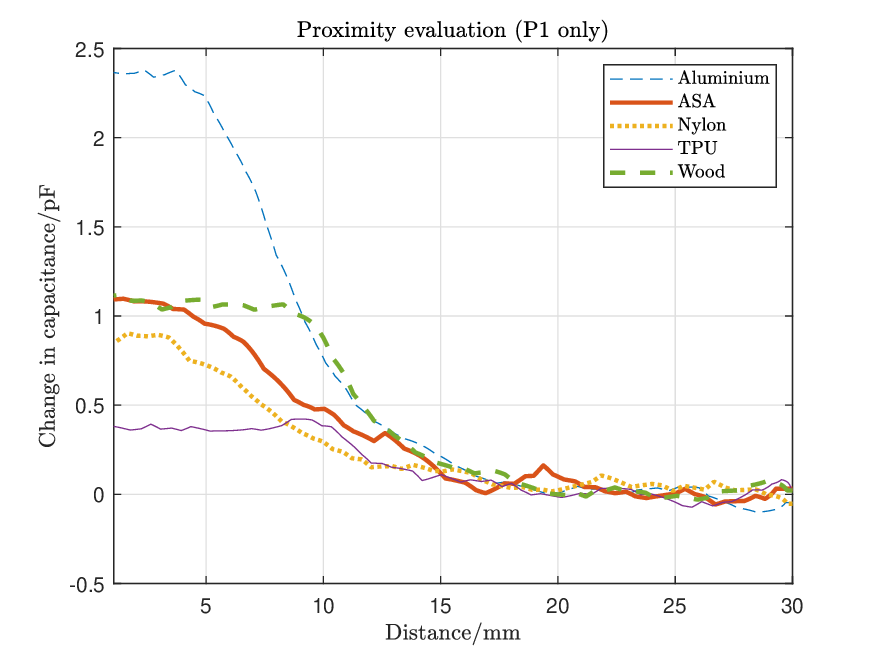}
\caption{Capacitance change of the proximity sensor P1 with different materials.}
\label{fig: prox1_CvsD}
\end{figure}

\begin{figure}[h!]
\centering
\includegraphics[width=\linewidth]{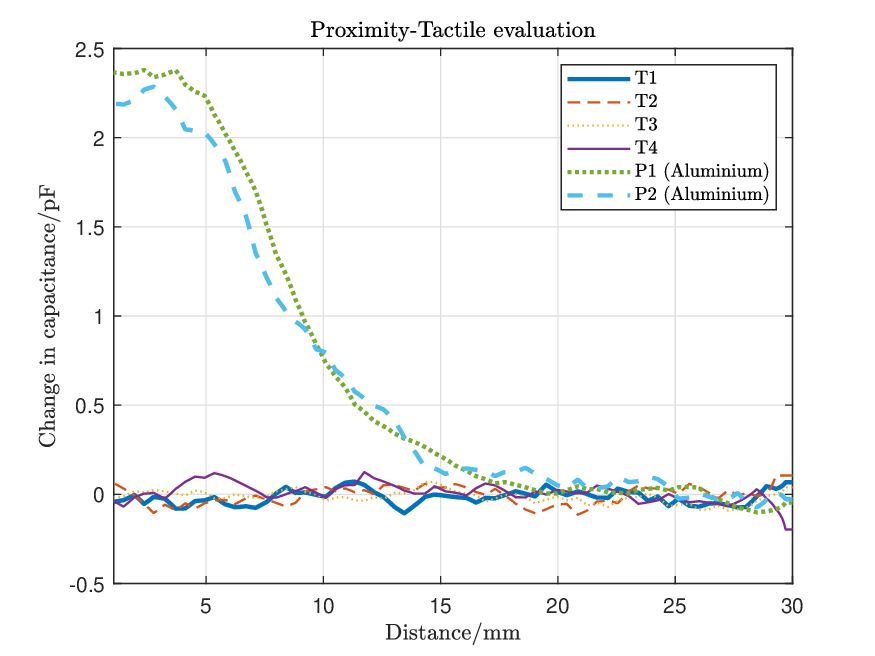}
\caption{Capacitance change of the tactile sensors and proximity sensor P1 with Aluminium.}
\label{fig: prox1_4tact_CvsD}
\end{figure}

In the proximity test, five different material samples are used to determine the material influence on the proximity sensors. These samples are Aluminum, wood, 3D-printed Acrylonitrile Styrene Acrylate (ASA), Thermoplastic polyurethane (TPU), and Nylon. The permittivity, $\SI{}{F/m}$, values of the used materials are as follows: wood (2 - 6), Acrylonitrile Styrene Acrylate (3.2), Thermoplastic polyurethane (4 - 8), and Nylon (3.5 - 5), and Aluminum as a conductor is considered to have almost infinite permittivity due to space charge polarization. All samples share the same dimensions, $dim = 2x2x4\; \SI{}{cm^3}$. The robot moves the end-effector that holds all samples (Fig.~\ref{fig: endEffectors}) such that one sample at a time approaches the surface of the capacitive pad in order to interfere with the electric field of the proximity sensors, yet without touching the pad. This process is done by gradually moving the sample down from a distance of $d_{s_x}= \SI{3}{cm}$ while recording the change in capacitance values of the proximity sensors. Fig.~\ref{fig: prox1_CvsD} shows the results of the P1 sensor. Furthermore, the capacitance values of the tactile sensors are recorded during the proximity tests, and it shows that there is no effect from the proximity experiments on the tactile measurements using all material samples. Fig.~\ref{fig: prox1_4tact_CvsD} shows this behavior with Aluminum. In the previous proximity experiments, both P1 and P2 behave similarly. The proximity test does not involve applying pressure on the sensor. Where the robot moves a sample gradually towards the sensors P1 and P2. As a results, the approaching sample bundles the electric field lines and increases the capacitance reading.

\section{Conclusions}
In this work, we have shown the design and the fabrication process of a soft capacitive pad with its two sensing functionalities, the proximity and the tactile (force) sensing modes. The use of layers of flexible dielectric (Dragon Skin silicone) and liquid metal (Galinstan) provides a stretchable and soft sensor design. The UR3e robot provides accurate positioning of the end-effectors during the experiments.

Both sensors categories, proximity and tactile, show different behaviours during the stretching test. On the one hand, the tactile sensors show an increase in their capacitance values due to the decreasing in their thicknesses and a possible increase in the overlapping area. This increase differs based on the position of the sensor on the pad, as this is related to the stress distribution within the pad itself. On the other hand, the proximity sensors show a decrease in their capacitance values while deforming the pad longitudinally, due to shrinking the proximity sensing areas over applying the tensile force.

The tactile sensors show an increase in their capacitance change values while applying normal force. This is also due to the decreasing sensor thicknesses. At this stage, this change differs between the four sensors due to inhomogeneous fabrication of the layers, which includes slightly different geometries of the used dielectric and liquid metal.  

The proximity sensors P1 and P2 share similar behaviours in the proximity test. Where their capacitance increases with approaching the surface of the sensing pad, while the tactile sensors keep their values constant. 

This capacitive pad represents the building block of the exteroception sensing of the next soft robotic gripper, due to its flexibility and compressibility. The sensor can be re-fabricated such that it has smaller thickness, more tactile and proximity sensing elements with better sensitivity.  

In order to improve the sensor robustness against false positive and false negative interactions, machine learning can be applied to distinguish between these events. As a result, the learning model can separate stretching from tactile and proximity interactions. Also, this can be achieved using model-based sensing approach (sensor fusion)\cite{escaida_navarro_model-based_2020}, where deformation is accounted for by using another sensing modality, like pressure sensing for instance.

\section*{Acknowledgments}
The research leading to this results partially received funding from the "European Regional Development Fund" (EFRE) 
and "REACT-EU" (as reaction of the EU to the COVID-19 pandemic) by the "Kärntner Wirtschaftsförderungs Fonds" (KWF) 
in the project Rose – Robust Tactile Sensing for Differentiated Robot Haptics (16048 \ 35031 \ 51422).

Special thanks to Pawel Michalec and Marius Laux for their support in preparing the 3D-printed parts.
\balance
\bibliographystyle{IEEEtran}

\bibliography{bibliography/references}

\end{document}